\documentclass{article}

\PassOptionsToPackage{numbers,compress}{natbib}
\usepackage[sglblindworkshop,final]{neurips_2026}
\workshoptitle{E-Values: From Statistics to ML}

\usepackage[utf8]{inputenc}
\usepackage[T1]{fontenc}
\usepackage{amsmath,amssymb,amsthm}
\usepackage{booktabs}
\usepackage{graphicx}
\usepackage{subcaption}
\usepackage{float}
\usepackage{microtype}
\usepackage{xurl}
\usepackage{xcolor}

\newtheorem{proposition}{Proposition}

\newcommand{\E}{\mathbb{E}}
\newcommand{\G}{\mathcal{G}}

\newcommand{\CGAuditClaims}{36}
\newcommand{\CGAuditSupports}{20}
\newcommand{\CGAuditInconclusives}{16}
\newcommand{\CGAuditObservations}{20{,}246}
\newcommand{\CGAuditProviderOutcomes}{36{,}000}
\newcommand{\CGAuditEvents}{20{,}322}
\newcommand{\CGAuditFamilies}{2}

\newcommand{\HPOIrisAdaptiveFwerFWER}{0.0}
\newcommand{\HPOIrisAdaptiveFwerFWERUpper}{4.2}

\newcommand{\HPOIrisAdaptiveFwerFalse}{0}
\newcommand{\HPOIrisAdaptiveFwerSupported}{692}
\newcommand{\HPOIrisAdaptiveFwerPower}{0.79}
\newcommand{\HPOIrisAdaptiveFwerMedianN}{50}

\newcommand{\HPOIrisAdaptiveFwerFinalAcc}{89.9}

\newcommand{\HPOIrisAdaptiveFwerHarmful}{0.0}

\newcommand{\HPOIrisAdaptiveFwerDiscoveries}{4.6}
\newcommand{\HPOIrisAdaptiveFwerTrainings}{4{,}664}

\newcommand{\HPOIrisAdaptiveFwerNullAttempted}{566}

\newcommand{\HPOIrisAdaptiveFwerPowerWeak}{0.12}
\newcommand{\HPOIrisAdaptiveFwerMedianNWeak}{214}

\newcommand{\HPOIrisGridFwerFWER}{0.0}
\newcommand{\HPOIrisGridFwerFWERUpper}{4.2}

\newcommand{\HPOIrisGridFwerFalse}{0}
\newcommand{\HPOIrisGridFwerSupported}{720}
\newcommand{\HPOIrisGridFwerPower}{0.81}
\newcommand{\HPOIrisGridFwerMedianN}{38}

\newcommand{\HPOIrisGridFwerFinalAcc}{90.5}

\newcommand{\HPOIrisGridFwerHarmful}{0.0}

\newcommand{\HPOIrisGridFwerTrainings}{4{,}671}

\newcommand{\HPOIrisAdaptiveElondFWER}{0.0}

\newcommand{\HPOIrisAdaptiveElondFDRUpper}{4.2}
\newcommand{\HPOIrisAdaptiveElondFalse}{0}
\newcommand{\HPOIrisAdaptiveElondSupported}{738}
\newcommand{\HPOIrisAdaptiveElondPower}{0.82}
\newcommand{\HPOIrisAdaptiveElondMedianN}{41}

\newcommand{\HPOIrisAdaptiveElondFinalAcc}{90.1}

\newcommand{\HPOIrisAdaptiveElondHarmful}{0.0}

\newcommand{\HPOIrisAdaptiveElondDiscoveries}{4.9}
\newcommand{\HPOIrisAdaptiveElondTrainings}{4{,}665}

\newcommand{\HPOIrisNaivePeekFWER}{27.3}
\newcommand{\HPOIrisNaivePeekFWERUpper}{37.5}

\newcommand{\HPOIrisNaivePeekFalse}{52}
\newcommand{\HPOIrisNaivePeekSupported}{1{,}221}
\newcommand{\HPOIrisNaivePeekPower}{0.96}
\newcommand{\HPOIrisNaivePeekMedianN}{8}

\newcommand{\HPOIrisNaivePeekFinalAcc}{93.3}

\newcommand{\HPOIrisNaivePeekHarmful}{0.7}

\newcommand{\HPOIrisNaivePeekDiscoveries}{8.1}
\newcommand{\HPOIrisNaivePeekTrainings}{4{,}750}

\newcommand{\HPOIrisNaivePeekPowerWeak}{0.71}

\newcommand{\HPOIrisNaivePooledFWER}{58.0}
\newcommand{\HPOIrisNaivePooledFWERUpper}{67.8}

\newcommand{\HPOIrisNaivePooledFalse}{157}
\newcommand{\HPOIrisNaivePooledSupported}{1{,}469}
\newcommand{\HPOIrisNaivePooledPower}{0.97}
\newcommand{\HPOIrisNaivePooledMedianN}{1}

\newcommand{\HPOIrisNaivePooledFinalAcc}{93.4}

\newcommand{\HPOIrisNaivePooledHarmful}{3.1}

\newcommand{\HPOIrisNaivePooledTrainings}{4{,}704}

\newcommand{\HPOIrisPilotOnlyFWER}{98.7}
\newcommand{\HPOIrisPilotOnlyFWERUpper}{99.7}

\newcommand{\HPOIrisPilotOnlyFalse}{1{,}093}
\newcommand{\HPOIrisPilotOnlySupported}{2{,}851}
\newcommand{\HPOIrisPilotOnlyPower}{1.00}

\newcommand{\HPOIrisPilotOnlyFinalAcc}{92.9}

\newcommand{\HPOIrisPilotOnlyHarmful}{13.5}

\newcommand{\HPOIrisPilotOnlyTrainings}{3{,}649}

\newcommand{\HPOIrisShaFWER}{7.3}
\newcommand{\HPOIrisShaFWERUpper}{14.8}

\newcommand{\HPOIrisShaFalse}{11}
\newcommand{\HPOIrisShaSupported}{150}

\newcommand{\HPOIrisShaFinalAcc}{96.5}

\newcommand{\HPOIrisShaHarmful}{0.0}
\newcommand{\HPOIrisShaOptimism}{0.17}
\newcommand{\HPOIrisShaOptimismLower}{0.13}

\newcommand{\HPOIrisShaTrainings}{4{,}608}

\newcommand{\HPOIrisShaCertifiedFWER}{0.0}
\newcommand{\HPOIrisShaCertifiedFWERUpper}{4.2}

\newcommand{\HPOIrisShaCertifiedFalse}{0}
\newcommand{\HPOIrisShaCertifiedSupported}{126}
\newcommand{\HPOIrisShaCertifiedPower}{0.71}
\newcommand{\HPOIrisShaCertifiedMedianN}{12}

\newcommand{\HPOIrisShaCertifiedFinalAcc}{96.3}

\newcommand{\HPOIrisShaCertifiedHarmful}{0.0}

\newcommand{\HPOIrisShaCertifiedTrainings}{4{,}721}

\newcommand{\HPOIrisSeeds}{150}

\newcommand{\HPOIrisOracleBest}{96.6}

\newcommand{\HPOIrisTracedTotal}{12}

\newcommand{\HPOIrisChecksTotal}{11}
\newcommand{\HPOIrisPeekVsCertifiedMean}{3.4}
\newcommand{\HPOIrisPeekVsCertifiedCILow}{0.5}
\newcommand{\HPOIrisPeekVsCertifiedCIHigh}{6.3}

\newcommand{\HPOIrisShaVsCertifiedMean}{0.2}

\newcommand{\HPOIrisUnpreviewedSeeds}{140}
\newcommand{\HPOIrisUnpreviewedFalse}{0}

\newif\ifLSSInterleavedResultsReady
\LSSInterleavedResultsReadytrue

\newcommand{\LSSInterleavedETPublishable}{0}

\newcommand{\LSSInterleavedETSelectedMeeting}{2}
\newcommand{\LSSInterleavedControlPublishableMeeting}{3}
\newcommand{\LSSInterleavedResultTable}{%
  \begin{table}[!ht]
  \centering
  \scriptsize
  \caption{\textbf{Fresh evaluation of four setting-matched two-turn pairs.} Publishable denotes the workflow gate; M/N/I means criterion met, null side, or indeterminate. The last column gives each fresh mean contrast $\widehat{\Delta}$ or policy robust-win probability $\widehat q$.}
  \label{tab:llmservingsim-interleaved}
  \setlength{\tabcolsep}{3pt}
  \begin{tabular}{@{}llrrcl@{}}
  \toprule
  Condition & Claim type & Selected & Publishable & M/N/I & Fresh estimate by pair \\
  \midrule
  EvidenceTree & Factor interaction & 2 & 0 & 2/0/0 & $\widehat{\Delta}\; p_{1}:0.266,\;p_{3}:0.266$ \\
  EvidenceTree & Policy rule & 2 & 0 & 0/2/0 & $\widehat q\; p_{0}:0.133,\;p_{2}:0.133$ \\
  No EvidenceTree & Factor interaction & 3 & 3 & 3/0/0 & $\widehat{\Delta}\; p_{0}:0.266,\;p_{2}:0.266,\;p_{3}:0.266$ \\
  No EvidenceTree & Policy rule & 1 & 1 & 0/1/0 & $\widehat q\; p_{1}:0.133$ \\
  \bottomrule
  \end{tabular}
  \end{table}
}

\title{EvidenceTree: An Auditable Confirmation Harness for Adaptive Scientific Agents}
\author{%
  Pierre-Luc Bacon$^{1,2,3}$\thanks{Corresponding author: \texttt{pierreluc@carbonforge.ai}}
  \quad Vincent Taboga$^{1}$
  \quad Jean-Maxime Larouche$^{1}$ \\
  $^{1}$CarbonForge \quad $^{2}$Universit\'e de Montr\'eal \quad $^{3}$Mila
}

\newcommand{\RepoURL}{\url{https://github.com/carbonforgeAI/EvidenceTree}}

\begin{document}
\maketitle
\setcounter{footnote}{0}

\begin{abstract}
Agentic discovery systems choose experiments and revise hypotheses, making it difficult to tell whether a claim was tested on evidence that influenced its formulation. While e-processes allow sequential testing, optional stopping, replication, and online claims, their guarantees require each test and error level to be fixed before its outcome is revealed, an order not enforced in agent workflows. We introduce EvidenceTree, an auditable confirmation harness based on e-values that supplies this control through typed Model Context Protocol (MCP) tools: the LLM may explore freely, but credentials and held-out outcomes stay behind a host-side provider interface until a claim is registered. Its compiler, a deterministic schema-checked routine, lowers typed claim, provider, and host-policy records into versioned intermediate representations and rejects incompatible plans. The ledger service then binds the plan to a resource and error level, retains every result, and replays its history exactly. In an all-null adaptive-search audit, retaining every result keeps false support below the declared level as retries grow, whereas an ablation that resets the e-value after inconclusive evidence does not. In a live hyperparameter search where every observation is a fresh training run, claims confirmed through EvidenceTree produced no false support in 150 matched episodes.
\end{abstract}

\section{Introduction}
\label{sec:intro}

Agentic discovery systems such as AIDE, the AI Scientist, AlphaEvolve, and the Model Discovery Agent now propose hypotheses, write code, choose experiments, inspect results, and revise what to try next \citep{jiang2025aide,yamada2025aiscientistv2,novikov2025alphaevolve,murphy2026mda}. As agents take on this loop, establishing that a final claim was tested on data that remained unseen during search becomes harder. The same held-out result may influence the claim, an inconclusive run may disappear, or many claims may be tried before one succeeds. Without a durable record, the final report does not reveal which occurred.

Because later hypotheses and experiments depend on earlier results, a confirmatory test must remain valid after an adaptive search. E-processes suit this setting because they allow data-dependent stopping, multiply across replications, and support online error control across claims \citep{howard2021confidence,vovk2021evalues,xu2024elond}. These guarantees, however, require the test and error level to be fixed before its outcome is seen. We introduce EvidenceTree, a harness that enforces this ordering at the tool boundary: typed MCP tools let the agent submit a claim for confirmatory testing, and a compiler fixes the executable test from provider-owned declarations before held-out data are opened.

The statistical ingredients are not new individually; the systems contribution
is to make their preconditions executable. An e-process cannot establish
outcome provenance, registration order, or evidence retention. EvidenceTree
assigns these duties across an investigator-facing MCP, a host-side provider
interface, a deterministic compiler, and an append-only ledger.

\begin{figure}[t]
  \centering
  \includegraphics[width=0.97\textwidth]{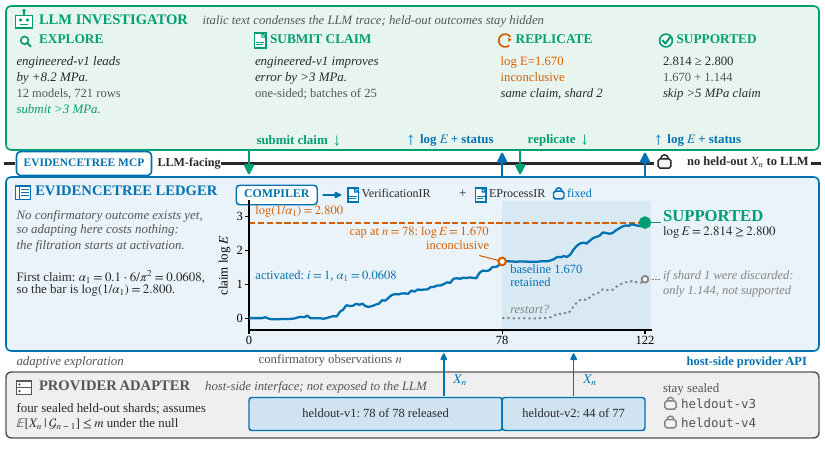}
  \caption{\textbf{Released evidence carries into replication.} After the LLM
  freezes a $>3$ MPa UCI Concrete improvement claim
  \citep{yeh1998concrete}, the compiler fixes both IRs before the provider
  opens held-out rows. The first batch ends inconclusive at $\log E=1.670$;
  replication resumes there and reaches $2.814\geq2.800$, whereas discarding
  the first would leave $1.144$. A stronger claim never activates, so its
  resources stay sealed.}
  \vspace{-6pt}
  \label{fig:pipeline}
\end{figure}

EvidenceTree contributes (1) a stateful MCP confirmation harness whose typed compiler combines the investigator's claim with provider declarations, rejects incompatible plans, and binds a versioned e-process intermediate representation (IR) to a resource and error level before release (Section~\ref{sec:system}); (2) composition of established e-value guarantees across optional stopping, replications, and online claims, with every result retained (Section~\ref{sec:guarantee}); and (3) audits of false support, release ordering, retention, and replay (Section~\ref{sec:eval}).

\section{System design}
\label{sec:system}

EvidenceTree is implemented through separate typed interfaces for the LLM and the provider. The full architecture is shown in Figure~\ref{fig:architecture}. Through MCP, the LLM explores with existing tools and submits a \texttt{Claim} naming the population, endpoint, estimand, and a one-sided or equivalence hypothesis. It can request lifecycle, state, and replay operations, but no provider credentials or outcome methods enter its tool list. EvidenceTree reaches the provider through a host-side interface that may be in-process or remote. The provider supplies a \texttt{MeasurementContract} and \texttt{VerificationProtocol} defining the observation, bounds, experimental unit, allocation, information boundary, and cap; the deployer creates each online-testing family.

Before release, the confirmation compiler checks the typed records of the investigator, provider, and host policy and deterministically lowers them into two versioned intermediate representations (IRs). \texttt{VerificationIR} fixes the design, endpoint, estimand, observation model, and cap; \texttt{EProcessIR} fixes the normalized null, backend, version, and replay constants. The compiler rejects mismatched endpoints or contracts, incompatible observations, unsafe bounds, and unsupported types. Separate digests bind the submitted records and the complete provider plan, but cannot verify their truth.

Three lifecycle operations enforce the release sequence. \emph{Prepare}
compiles an outcome-free provider plan and reserves its resource. \emph{Activate} assigns the claim index and error level; a replication reuses them and the accumulated log e-value. Only \emph{Collect} opens the resource: the provider sends outcomes to EvidenceTree, while the investigator receives $\log E$ and status. Inconclusive evidence remains in the total, the append-only log records what was fixed and retained, and strict replay recompiles the stored  declarations (Appendix~\ref{app:compiler}).

In Figure~\ref{fig:pipeline}, the LLM screens twelve regressors and then
commits to a $>3$ MPa improvement claim. The first held-out batch closes
inconclusive but remains in the product; replication supports the claim even
though the second batch would not alone. The LLM controls exploration and
claim selection, the provider controls the hidden resource, and EvidenceTree
controls release and retention; the harness neither makes the claim interesting nor verifies
provider assumptions.

\section{Statistical guarantees}
\label{sec:guarantee}

Release order and evidence retention are necessary but not sufficient for valid support: provider outcomes must satisfy the registered null, and error must be allocated across adaptively chosen claims.

Within one compiled verification, validity depends on a conditional-mean constraint on each normalized provider outcome. For verification $r$ of claim $i$ on a held-out dataset, simulator run, or laboratory batch, let $\G_{i,r,n-1}$ contain the exploration history and every outcome released before observation $n$. For a greater-than claim, the compiler maps the bounded observation to $X_{i,r,n}\in[0,1]$ with null boundary $m_{i,r}$, and the provider must satisfy

\begin{equation}
  \E[X_{i,r,n}\mid\G_{i,r,n-1}]\leq m_{i,r}
  \quad\text{under the directional null.}
  \label{eq:null}
\end{equation}

The provider is responsible for Equation~\eqref{eq:null}: it makes the inequality hold by controlling how confirmatory outcomes are generated and released, and EvidenceTree does not verify it. Given Equation~\eqref{eq:null}, any stake $\lambda_{i,r,n}\in[0,1/m_{i,r}]$ chosen from the past makes $\prod_n\{1+\lambda_{i,r,n}(X_{i,r,n}-m_{i,r})\}$ a test supermartingale, so its value at any stopping time is an e-value
\citep{shafer2021betting,waudbysmith2024betting,ramdas2023savi}. Less-than claims mirror the outcome; equivalence claims take the smaller of two one-sided e-values \citep{schuirmann1987tost,berger1982iut}.

Across replications, every completed e-value must remain in the product. Let $\widetilde E_{i,r}$ be replication $r$'s final value. When a new replication begins, earlier e-values are fixed, and Equation~\eqref{eq:null} must hold for its outcomes conditional on them. Repeated conditioning gives $\E[\prod_{s\le r}\widetilde E_{i,s}\mid\G_{i,0}]\leq1$ under the null, even when an earlier result prompted replication \citep{vovk2021evalues}. Discarding an unfavorable replication and retrying from $E=1$ overstates the evidence, so EvidenceTree keeps every completed $\log\widetilde E_{i,r}$ in the claim's running sum.

After combining a claim's replications into one e-value, EvidenceTree must allocate error across adaptively launched claims. For an unbounded sequence, we use the inverse-square allocation $\gamma_i=6/(\pi^2i^2)$, as do \citet{tian2021onlinefwer}; $6/\pi^2$ normalizes the weights to sum to one, though any fixed nonnegative weights totaling at most one work. Alpha spending sets $\alpha_i=\alpha\gamma_i$, while asynchronous e-LOND sets
\begin{equation}
  \alpha_i=\alpha\gamma_i(K_i+1),
  \label{eq:online}
\end{equation}
where $K_i$ counts claims already supported when claim $i$ first activates, never claims merely pending \citep{tian2021onlinefwer,zrnic2021async,xu2024elond}. A claim is supported when $\widetilde E_i\geq1/\alpha_i$, which rejects its registered null.

\begin{proposition}[Composition]
\label{prop:guarantee}
Suppose Equation~\eqref{eq:null} (mirrored when needed) holds under every true null conditional on everything known before an outcome, including the choice to replicate. Stakes are chosen before outcomes, and each capped verification closes before the next replication. Then the product over completed replications is a valid claim e-value given the preactivation history. Alpha spending with fixed nonnegative weights summing to at most one controls FWER at level $\alpha$. Under the asynchronous model of \citet{zrnic2021async}, Equation~\eqref{eq:online} controls FDR after each fixed number of launched claims, for launched and completed claims under arbitrary dependence \citep[Theorem~5]{xu2024elond}.
\end{proposition}

Proposition~\ref{prop:guarantee} applies these guarantees to EvidenceTree, including distinct claims run concurrently by subagents within one family: only completed supports enter $K_i$, while each claim e-value remains valid given the full scheduling history (Appendix~\ref{app:proof}).

\section{Evaluation}
\label{sec:eval}

Three audits each isolate one obligation of the harness; the appendices
carry the remaining results.\footnote{The code and the frozen records are at \RepoURL.}

\subsection{All-null search: a discarded inconclusive result inflates false support}
\label{sec:eval-synthetic}

A scripted investigator searches an eight-way tree over 5{,}000 seeds; every
confirmation draw is a fair $\pm1$, so every claim is null, and a chance
support opens new candidates, so later claims depend on earlier outcomes
(Appendix~\ref{app:experiments}). Table~\ref{tab:statistical-audit}
varies only what happens when a verification reaches its cap without
support, with claim index, level, fresh stream, and budget matched. Discarding the terminal e-value and restarting from
$E=1$ raises false support from 1.70\% with no retry to 53.98\% when retried
to the budget; keeping every terminal factor in the product leaves it at
2.28\%. Without an across-claim rule, a valid per-claim e-process still
fails in 15\% of runs, and a fixed-sample test at every look
\citep{armitage1969repeated} in 43\% (Table~\ref{tab:procedure-audit}).

\begin{table}[H]
\centering
\footnotesize
\caption{\textbf{Retaining evidence stays below $5\%$; resets reach $53.98\%$
when retried to the budget.} False-support runs among 5,000 all-null seeds,
adaptive e-LOND, by maximum retries.}
\label{tab:statistical-audit}
\setlength{\tabcolsep}{3.5pt}
\renewcommand{\arraystretch}{0.88}
\begin{tabular*}{\linewidth}{@{\extracolsep{\fill}}lrrrrr@{}}
\toprule
Rule / maximum retries & $0$ & $1$ & $2$ & $3$ & budget \\
\midrule
Discard evidence; restart from $E=1$ (ablation) & $1.70$ & $3.46$ & $5.02$ & $6.60$ & $53.98$ \\
\textbf{Retain evidence; continue product (EvidenceTree)} & \textbf{$1.70$} & \textbf{$2.80$} & \textbf{$3.30$} & \textbf{$3.48$} & \textbf{$2.28$} \\
\bottomrule
\end{tabular*}
\vspace{-4pt}
\end{table}

\subsection{Live integrations: exact replay and descriptive filtering}
\label{sec:eval-causalgame}

In a preregistered campaign of 18 scenario--trial pairs under two agent
conditions \citep{chen2026causalgame}, an LLM explores a drone-fleet
intervention in each of 36 sessions and submits a design and survival
claim; only then does the host-side provider run the pinned simulator on
1{,}000 held-out drones (Appendix~\ref{app:causalgame}). All
\CGAuditClaims{} claims were fixed before their simulation, every provider
receipt matched the outcome prefix in the ledger, strict per-claim replay
passed for \CGAuditClaims{}/\CGAuditClaims{}, and both family ledgers
replayed exactly over \CGAuditEvents{} events, retaining \CGAuditSupports{}
supported and \CGAuditInconclusives{} inconclusive claims; it is a systems
trace, not a benchmark score.

On LLMServingSim \citep{cho2024llmservingsim,cho2025llmservingsim2}, a
simulator of LLM inference servers, four matched pairs of episodes followed a
precommitted two-turn protocol. EvidenceTree
withheld all 4 selected claims; fresh evaluation later found that
\LSSInterleavedETSelectedMeeting{}/4 met their criteria and 2/4 landed on the
null side. The ungated control would publish 4/4, of which
\LSSInterleavedControlPublishableMeeting{}/4 met. Only EvidenceTree used
protected simulations and lifecycle actions, so compute was unequal and the
comparison is descriptive
(Appendix~\ref{app:llmservingsim-interleaved}).

\subsection{Live hyperparameter search: no promotion on a false claim}
\label{sec:eval-hpo}

On Iris, a best-first search over an 840-point MLP grid tests $>1$-point
accuracy gains using fresh pairs of training runs. Across \HPOIrisSeeds{}
matched 4{,}800-run episodes, an unseen 500-seed oracle found false promotion
in \HPOIrisPilotOnlyFWER\% of pilot-mean runs and
\HPOIrisNaivePeekFWER\% of repeatedly peeked $z$-test runs, versus none through
EvidenceTree (Table~\ref{tab:hpo}). The certified search ends
\HPOIrisPeekVsCertifiedMean{} points below the $z$-test variant because it
forgoes weak gains (power \HPOIrisAdaptiveFwerPowerWeak{}; full design and
other arms in Appendix~\ref{app:hpo}).

\begin{table}[b]
\centering
\scriptsize
\caption{\textbf{Confirming promotions through EvidenceTree made no false
support in live training; promoting on the pilot mean did in 99\% of runs and
a $z$-test at every look in 27\%.} Local search on Iris, \HPOIrisSeeds{}
matched seeds (all arms: Table~\ref{tab:hpo-iris}).}
\label{tab:hpo}
\setlength{\tabcolsep}{2.5pt}
\renewcommand{\arraystretch}{0.88}
\begin{tabular*}{\linewidth}{@{\extracolsep{\fill}}lrrr@{}}
\toprule
Decision rule & False-support runs (\%) $\downarrow$ & Obs. per support & Final true acc.\ (\%) \\
\midrule
Pilot mean only (no confirmation) & $\HPOIrisPilotOnlyFWER$ & $0$ & $\HPOIrisPilotOnlyFinalAcc$ \\
$z$-test at every look & $\HPOIrisNaivePeekFWER$ & $\HPOIrisNaivePeekMedianN$ & $\HPOIrisNaivePeekFinalAcc$ \\
\textbf{EvidenceTree, adaptive, $\alpha$ spending} & $\mathbf{\HPOIrisAdaptiveFwerFWER}$ & $\mathbf{\HPOIrisAdaptiveFwerMedianN}$ & $\mathbf{\HPOIrisAdaptiveFwerFinalAcc}$ \\
\bottomrule
\end{tabular*}
\vspace{-8pt}
\end{table}

\section{Related work and limitations}
\label{sec:limits}

HEP and TRACE record structured histories but do not control held-out release
\citep{takahara2026hep,chang2026trace}. EvidenceOS adds sandboxed program
execution and repeated-query disclosure accounting
\citep{verdicchio2026evidenceos}. EvidenceTree instead binds provider
declarations before release but omits both.

Reusable holdouts limit disclosures to make one sample reusable
\citep{dwork2015reusable,dwork2015generalization}; EvidenceTree assumes
conditional validity and does not protect unrestricted reuse. Before
confirmation, LLMs may select hypothesis-favoring tests \citep{jhaveri2026failing} or
learn to game their evaluations \citep{denison2024subterfuge}, while
POPPER sequentially combines e-values from falsification tests of one hypothesis \citep{huang2025popper}. E-valuator controls
false alarms along one trajectory \citep{sadhuka2025evaluator}; EvidenceTree
instead combines replications and allocates error across claims.

EvidenceTree cannot detect motives, choose tests, judge scientific fit, verify
providers, or block other leakage. The hyperparameter audit uses small
networks, a myopic explorer, and an estimated oracle (Appendix~\ref{app:hpo}). EvidenceTree handles bounded scalar or Bernoulli outcomes and one-sided or
equivalence claims; online FDR holds after each fixed number of launched claims.

\clearpage
\bibliographystyle{plainnat}
\bibliography{references}

\clearpage
\appendix
\raggedbottom
The appendix answers three questions left by the four-page manuscript: what the
compiler fixes before release, why the resulting e-values compose, and how each
reported audit was constructed, including the live hyperparameter search. It
follows that order and ends with societal impact. The code, the frozen records
of every audit, and the commands that regenerate each figure and table are at
\RepoURL.
\section{EvidenceTree Architecture}
\label{app:architecture}

\begin{figure}[t]
  \centering
  \includegraphics[width=\textwidth]{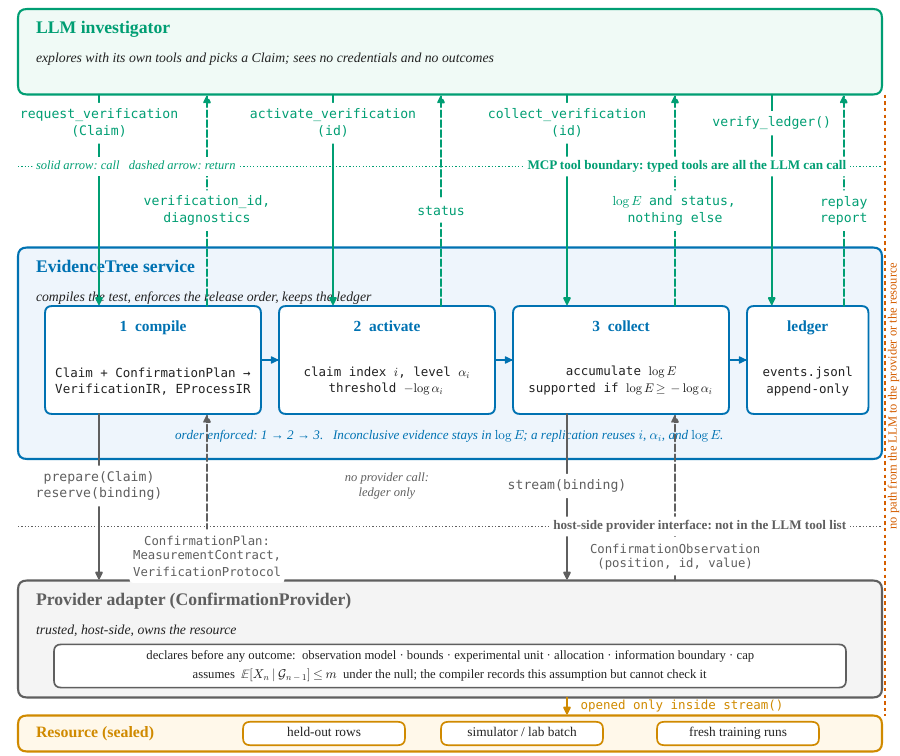}
  \caption{\textbf{The LLM reaches the service only through typed MCP tools;
  the service reaches the resource only through the host-side provider.}
  Each column is one lifecycle step, and each label sits on the arrow it
  describes: solid arrows are calls, dashed arrows are returns. Compile
  lowers the claim and the provider's plan into \texttt{VerificationIR} and
  \texttt{EProcessIR}; activate assigns the claim index $i$ and level
  $\alpha_i$ and reads no outcome; only collect opens the provider stream,
  and the LLM receives $\log E$ and a status. Every step appends to the
  ledger, which \texttt{verify\_ledger()} replays. The provider declares its
  measurement before any outcome and carries the conditional-null assumption
  that the compiler records but cannot check. No path runs from the LLM to
  the provider or the sealed resource.}
  \vspace{-6pt}
  \label{fig:architecture}
\end{figure}

Figure~\ref{fig:architecture} shows the three actors and the two boundaries
between them: the LLM calls typed MCP tools, the service calls the host-side
provider, and no path joins the LLM to the provider or the resource.
Appendix~\ref{app:compiler} specifies the records each actor fixes before
release.

\section{System contract and compiler}
\label{app:compiler}

Before any outcome is released, EvidenceTree fixes three records: the
scientific claim of the investigator, and the measurement contract and
verification protocol of the provider. A compiler policy owned by the host also
fixes the permitted statistical backend and its constants. The investigator
may be a human, script, or agent, while the provider may be a dataset custodian,
simulator, benchmark server, or laboratory. These responsibilities are recorded
separately:

\begin{center}
\small
\begin{tabular}{p{0.24\linewidth}p{0.68\linewidth}}
\toprule
Record & Information fixed before outcome release \\
\midrule
\texttt{Claim} & Population, endpoint, estimand, and one-sided or equivalence
hypothesis supplied by the investigator. \\
\texttt{MeasurementContract} & Experimental unit, observation model,
measurement definition, finite support, and conditional-null assumption
supplied by the provider. \\
\texttt{VerificationProtocol} & Design, comparison, allocation, information
boundary, and positive sample cap supplied by the provider. \\
\texttt{CompilerPolicy} & Permitted betting backend and numerical constants
supplied by the host. \\
\bottomrule
\end{tabular}
\end{center}

The compiler interprets only the fields that it needs to select and
parameterize an executable test. It checks, for example, that endpoints agree, that probability
estimands use Bernoulli observations, that bounds and null boundaries are
compatible, and that the protocol names the submitted contract. The compiler
rejects missing, unknown, or unsupported fields. Scientific descriptions,
justifications of the declared support, and attestations of data access remain
attached for audit because they may explain the plan, but the compiler cannot
establish that they are true.

\subsection{Deterministic lowering}

Once the three records pass the compatibility checks, compilation combines them
with the host policy and deterministically lowers the result:
\[
  \begin{aligned}
    &\texttt{Claim}+\texttt{MeasurementContract}
      +\texttt{VerificationProtocol}+\texttt{CompilerPolicy}\\
    &\qquad\longrightarrow
      \texttt{VerificationIR}+\texttt{EProcessIR}\\
    &\qquad\longrightarrow \texttt{CompiledVerification}.
  \end{aligned}
\]
\texttt{VerificationIR} fixes the checked identifiers, endpoint, estimand,
observation model, and cap. \texttt{EProcessIR} fixes the normalization, raw
support, null direction and boundary, backend version, and numerical constants
needed for replay. Source digests bind the three submitted records, and the
run manifest records the compiler policy. Because the backend is selected by
the policy of the host rather than by free-form claim text, free-form text
cannot change it.

The current compiler supports bounded scalar and Bernoulli observations; a
Bernoulli probability claim becomes a bounded mean on $[0,1]$. For a raw
endpoint $Y$ with declared support $[a,b]$ and null boundary $c$, where
$a<c<b$, the compiled normalization is $X=(Y-a)/(b-a)$ with boundary
$m=(c-a)/(b-a)$, and the runtime rejects any value outside $[a,b]$. Unsupported
observation types fail compilation. In particular, the compiler does not clip
an unbounded endpoint, turn a scalar into an indicator, or change the estimand
to fit an available backend.

The host policy selects one of two betting backends, and
\citet{waudbysmith2024betting} describe both stake rules. The grid backend
averages the wealth of several fixed stakes. The adaptive backend bets a
truncated plug-in estimate of the Kelly stake, which it computes from past
outcomes only. Both backends persist their full numerical configuration.

\subsection{Preparation, activation, and collection}

Compilation reads no outcome and changes no e-value. \emph{Prepare} obtains an
outcome-free provider plan, compiles it, reserves a specific resource, and
appends the raw plan and compiled artifact to the ledger. If compilation fails,
no verification is created.

\emph{Activate} then registers a new claim in its online-testing family,
assigns its index and local level, and still reads no outcome. Activating the
same claim on a fresh resource after a verification closes without support
creates a replication: it keeps the index, level, threshold, and accumulated
log e-value. A run may hold several active claims, but each claim has at most
one active verification. The trusted host must keep related claims in one
family, because a fresh run resets the error accounting. Only \emph{Collect}
may open the provider stream. Outcomes
therefore come from the bound provider rather than from the investigator, and an
inconclusive terminal result still enters the product of e-values for the claim.

Strict replay later recompiles the stored preparation event and checks the
plan, claim, source, and compilation digests. The ledger also rejects gaps and
conflicting retries, and it accepts an exact duplicate without recording it
twice. Together, these checks make interruption and replay auditable.

These operations record obligations but do not make them true. The provider and
the deployer remain responsible for keeping the data secret, executing the
protocol faithfully, respecting the declared support and experimental units,
and isolating credentials. The MCP
adapter is the investigator-facing transport; the host-side provider interface
is the separate channel that supplies outcomes. Consequently, the client may
request lifecycle, state, cancellation, and replay operations, but it cannot
create providers, submit observations, or supply e-values.

\section{Proof of Proposition~\ref{prop:guarantee}}
\label{app:proof}

The proof moves through the same three levels as the implementation: one
verification, repeated resources for one claim, and the online sequence of
claims. Each step applies a published result, which we cite where it is used.

Fix a claim, replication, and directional component, and condition on the
history before that replication. On the component null, predictability of the
stake and Equation~\eqref{eq:null} give
\[
  \E[1+\lambda_{i,r,n}(X_{i,r,n}-m_{i,r})
      \mid\G_{i,r,n-1}]\leq1.
\]
The stake lies in $[0,1/m_{i,r}]$, so each factor is nonnegative, and the
product of the factors is a nonnegative test supermartingale that starts at one
\citep{waudbysmith2024betting,ramdas2023savi}. By optional stopping, its value
$\widetilde E_{i,r}$ at the compiled cap, or at an earlier stopping time
adapted to the verification history, has conditional expectation at most one.
A less-than claim mirrors the normalized outcome and the boundary, so the same
argument applies, and a convex mixture of such processes satisfies the same
inequality. An equivalence claim runs one greater-than and one less-than test
at its lower and upper bounds and uses the minimum of the two values
\citep{schuirmann1987tost}. Under either part of the union null, the minimum is
no larger than the value of the test whose null holds \citep{berger1982iut}.

A claim whose verification closes without support may continue on a fresh
provider resource. When replication $r$ activates, all earlier terminal values
are fixed, and the provider must satisfy Equation~\eqref{eq:null} conditional
on the enlarged history. Conditioning in turn before every fresh replication
and applying the tower property gives, for the $q_i$ completed replications of
claim $i$,
\begin{equation}
  \widetilde E_i=\prod_{r=1}^{q_i}\widetilde E_{i,r},
  \qquad
  \E[\widetilde E_i\mid\G_{i,0}]\leq 1
  \quad\text{under any true registered null},
  \label{eq:conditional-e}
\end{equation}
where $\G_{i,0}$ contains the history before the first activation of the
claim. This is the product rule for sequential e-values
\citep{vovk2021evalues}. A decision to replicate may depend on outcomes,
because the inequality is conditional on that history. The inequality fails if
the product is reset after an unfavorable verification.

Let $\mathcal H_0$ index the true registered nulls and
$I_i=\mathbf 1\{\widetilde E_i\geq1/\alpha_i\}$. Conditional Markov's
inequality and Equation~\eqref{eq:conditional-e} give, for every
$i\in\mathcal H_0$,
\[
  \E[I_i\mid\G_{i,0}]
  \leq \alpha\gamma_i
       \E[\widetilde E_i\mid\G_{i,0}]
  \leq \alpha\gamma_i
\]
under alpha spending. Taking expectations and applying the countable union
bound over $\mathcal H_0$ gives FWER at most
$\alpha\sum_{i\in\mathcal H_0}\gamma_i\leq\alpha$, as in online alpha spending
\citep{tian2021onlinefwer}.

Equation~\eqref{eq:conditional-e} supplies valid claim-level e-values to the
asynchronous e-LOND procedure. Its FDR guarantee after each fixed number of
launched claims follows from the asynchronous arbitrary-dependence result of
\citet[Theorem~5]{xu2024elond}, because $K_i$ contains completed supports only.
The runtime computes $K_i$ from completed supports, but it does not verify that
a deployment satisfies the asynchronous model of \citet{zrnic2021async}. The
cited result does not provide a supremum-over-time guarantee: EvidenceTree does
not claim $\E[\sup_t V_t/(R_t\vee1)]\leq\alpha$.

\section{Synthetic false-support audit}
\label{app:experiments}

Table~\ref{tab:statistical-audit} tests whether the statistical bookkeeping
in the implementation remains valid when earlier results determine which claims
are tested next. To make this adaptivity part of the audit, each run uses an
eight-way tree in which support controls which claims become available. At
every reached node, the investigator receives eight candidates, draws eight
pilot observations for each, ranks them by their pilot means, and tests them in
that order. A claim that crosses its threshold opens eight candidates at the
next depth; otherwise that branch closes. Consequently, a chance support
changes the subsequent search rather than merely adding one error to a fixed
list.

Every pilot and confirmation observation is a fair Rademacher draw in
$\{-1,+1\}$.  Pilot and confirmation streams are disjoint, and each draw is a
deterministic SHA-256 function of the seed, tree edge, stream name, and draw
index. Every confirmatory null is therefore true, and two procedures that
reach the same seed, claim, attempt, and index see the same draw. A
verification can use at most 128 confirmation observations, a
tree has depth five, and a run can use at most 8,192 confirmation observations.
The reported false-support rate is the fraction of seeds for which at least one
claim is supported among seeds 0 through 4,999.

The first two rows of Table~\ref{tab:procedure-audit} isolate two familiar
failures. Reapplying a fixed-sample Hoeffding test at every look ignores
optional stopping, while assigning a valid adaptive e-process level $0.05$ to
every claim ignores the growing number of claims.  The remaining rows combine a
grid or adaptive bounded-mean e-process with alpha spending or e-LOND.

\begin{table}[!ht]
\centering
\footnotesize
\caption{\textbf{Each part of the protocol is needed.} Runs with false
support among 5,000 all-null seeds by procedure; ``no correction'' is
$\alpha_i=.05$ per claim, bold the complete protocol.}
\label{tab:procedure-audit}
\setlength{\tabcolsep}{3.5pt}
\renewcommand{\arraystretch}{0.88}
\begin{tabular*}{\linewidth}{@{\extracolsep{\fill}}lcr@{}}
\toprule
Procedure & Across-claim rule & False-support runs (\%) $\downarrow$ \\
\midrule
Fixed-sample Hoeffding test at every look & No correction & $43.22$ \\
Per-claim adaptive e-process & No correction & $15.42$ \\
\textbf{EvidenceTree: grid e-process} & \textbf{$\alpha$ spending} & \textbf{$1.98$} \\
\textbf{EvidenceTree: adaptive e-process} & \textbf{$\alpha$ spending} & \textbf{$1.70$} \\
\textbf{EvidenceTree: adaptive e-process} & \textbf{e-LOND} & \textbf{$1.70$} \\
\bottomrule
\end{tabular*}
\end{table}

\subsection{Discarding or retaining an inconclusive result}
\label{app:restart}

The conditions in Table~\ref{tab:statistical-audit} differ only in what
happens after a verification reaches its 128-observation cap without crossing
its threshold.  Under the reset ablation, the investigator opens a fresh independent
confirmation stream for the same claim, keeps the original claim index and
allocated level, discards the terminal e-value, and starts again from $E=1$.
The matched EvidenceTree condition opens the same stream but adds its log
e-value to the terminal log e-value from every earlier attempt.  At each
continuation, the two conditions therefore use the same claim, index, level,
fresh stream, and total episode budget; only evidence retention differs.  Their
later search paths can diverge because support determines which nodes expand.

The finite-retry conditions permit one, two, or three continuations.  The
budget-limited condition continues until the run exhausts its 8,192-observation
budget.  Resetting then gives the first inconclusive claim as many as 64
attempts to cross the same threshold, and false support rises to $53.98\%$.
Retaining every factor instead produces one sequentially composed claim e-value
and gives $2.28\%$ false support. This budget-limited rate need not exceed the
three-continuation rate because a long first claim leaves fewer distinct claims
to test in the branching search.

\section{Live hyperparameter search audit}
\label{app:hpo}
\label{app:hpo-arms}

The search space is an 840-point grid of configurations for a network with
one tanh hidden layer, trained by full-batch gradient descent on UCI Iris
\citep{fisher1936iris}. Two configurations are neighbors when they differ by one
step along one axis. One observation trains the incumbent and the candidate on
a fresh stratified $2{:}1$ split with fresh initializations. Each observation is seeded by a SHA-256 hash of the episode, stream, and
position. The observation is
the difference in validation accuracy, clipped to $[-0.10,0.10]$; between
neighbors, the unclipped difference has a standard deviation of up to 34
points. A claim states that the expected clipped difference of the candidate
exceeds $\delta=0.01$. The provider declares the bounds, a cap of 256
observations, and the conditional-null assumption, and the compiler emits the
same \texttt{EProcessIR} for every claim.

Two explorers share one confirmation path and a budget of 4{,}800 training
runs per episode. \emph{Best-first local search} screens each neighbor of the
incumbent with eight paired pilot draws, which are disjoint from every
confirmation stream. It proposes up to three of the best neighbors whose pilot
mean exceeds $\delta$, and a supported claim becomes the incumbent. \emph{Successive halving} (SHA)
\citep{jamieson2016sha,li2018hyperband} draws brackets of 64 random
configurations and halves them six times on shared fresh seeds. The eight
arms (Table~\ref{tab:hpo-iris}) differ in the explorer and the promotion rule. Certified
arms confirm each claim through EvidenceTree on a fresh live-training stream
with the adaptive or grid e-process under alpha spending or e-LOND at
$\alpha=0.05$; certified SHA explores with half the budget and then claims
its winners and finalists in rank order. Two naive arms recompute a one-sided
$z$-test after every observation; one of them also counts the eight pilot draws
that selected the claim. Two uncertified ablations promote on exploration
evidence alone: the local search promotes on its pilot mean, and SHA reports
its bracket winner with its observed mean. For each certified arm, three seeds
run through the MCP service. They pass strict replay and match the in-process
implementation, which runs the remaining seeds.

After the sweep, each claim is scored on exactly the declared estimand
against an oracle of 500 seeds per configuration (standard error about 0.2
points). The oracle seeds are disjoint from every pilot and confirmation
stream, and no policy reads the oracle. A supported claim is a false support
when its oracle gap does not exceed $\delta$, and it is harmful when the gap is
at most zero. Six pass/fail checks were written down before the sweep ran. One
of them requires every certified arm to keep the 99\% Wilson upper bound on the
rate of any false support (on FDR, for e-LOND) at or below $6.5\%$. A pilot
run before the sweep used seeds 1 to 10, which the confirmatory range includes.
Scored on seeds 11 to 150 alone, every check still passes, with
\HPOIrisUnpreviewedFalse{} false supports in \HPOIrisUnpreviewedSeeds{}
episodes per certified arm.

\subsection{Results}
\label{app:hpo-results}

\begin{table}[!ht]
\centering
\footnotesize
\caption{\textbf{Every certified arm made no false support; every uncertified
rule did.} \HPOIrisSeeds{} seeds per arm: false-support runs with 99\% Wilson
upper bound, false and supported claims pooled over seeds, power among truly
improving claims, median observations per supported claim, final true
accuracy (optimum \HPOIrisOracleBest\%), harmful supports, and training runs
per episode.}
\label{tab:hpo-iris}
\setlength{\tabcolsep}{4pt}
\begin{tabular}{@{}lrrrrrrrr@{}}
\toprule
Arm & False runs (\%) & Upper & False/supp. & Power & Obs. & Acc. (\%) & Harmful (\%) & Runs \\
\midrule
adaptive, $\alpha$ spending & \HPOIrisAdaptiveFwerFWER & \HPOIrisAdaptiveFwerFWERUpper & \HPOIrisAdaptiveFwerFalse/\HPOIrisAdaptiveFwerSupported & \HPOIrisAdaptiveFwerPower & \HPOIrisAdaptiveFwerMedianN & \HPOIrisAdaptiveFwerFinalAcc & \HPOIrisAdaptiveFwerHarmful & \HPOIrisAdaptiveFwerTrainings \\
grid, $\alpha$ spending & \HPOIrisGridFwerFWER & \HPOIrisGridFwerFWERUpper & \HPOIrisGridFwerFalse/\HPOIrisGridFwerSupported & \HPOIrisGridFwerPower & \HPOIrisGridFwerMedianN & \HPOIrisGridFwerFinalAcc & \HPOIrisGridFwerHarmful & \HPOIrisGridFwerTrainings \\
adaptive, e-LOND & \HPOIrisAdaptiveElondFWER & \HPOIrisAdaptiveElondFDRUpper$^{\dagger}$ & \HPOIrisAdaptiveElondFalse/\HPOIrisAdaptiveElondSupported & \HPOIrisAdaptiveElondPower & \HPOIrisAdaptiveElondMedianN & \HPOIrisAdaptiveElondFinalAcc & \HPOIrisAdaptiveElondHarmful & \HPOIrisAdaptiveElondTrainings \\
$z$-test at every look & \HPOIrisNaivePeekFWER & \HPOIrisNaivePeekFWERUpper & \HPOIrisNaivePeekFalse/\HPOIrisNaivePeekSupported & \HPOIrisNaivePeekPower & \HPOIrisNaivePeekMedianN & \HPOIrisNaivePeekFinalAcc & \HPOIrisNaivePeekHarmful & \HPOIrisNaivePeekTrainings \\
$z$-test pooled with pilot & \HPOIrisNaivePooledFWER & \HPOIrisNaivePooledFWERUpper & \HPOIrisNaivePooledFalse/\HPOIrisNaivePooledSupported & \HPOIrisNaivePooledPower & \HPOIrisNaivePooledMedianN & \HPOIrisNaivePooledFinalAcc & \HPOIrisNaivePooledHarmful & \HPOIrisNaivePooledTrainings \\
pilot mean only & \HPOIrisPilotOnlyFWER & \HPOIrisPilotOnlyFWERUpper & \HPOIrisPilotOnlyFalse/\HPOIrisPilotOnlySupported & \HPOIrisPilotOnlyPower & 0 & \HPOIrisPilotOnlyFinalAcc & \HPOIrisPilotOnlyHarmful & \HPOIrisPilotOnlyTrainings \\
\midrule
SHA, reports winner & \HPOIrisShaFWER$^{\ddagger}$ & \HPOIrisShaFWERUpper & \HPOIrisShaFalse/\HPOIrisShaSupported & n/a & 0 & \HPOIrisShaFinalAcc & \HPOIrisShaHarmful & \HPOIrisShaTrainings \\
SHA, adaptive, $\alpha$ spending & \HPOIrisShaCertifiedFWER & \HPOIrisShaCertifiedFWERUpper & \HPOIrisShaCertifiedFalse/\HPOIrisShaCertifiedSupported & \HPOIrisShaCertifiedPower & \HPOIrisShaCertifiedMedianN & \HPOIrisShaCertifiedFinalAcc & \HPOIrisShaCertifiedHarmful & \HPOIrisShaCertifiedTrainings \\
\bottomrule
\multicolumn{9}{@{}p{\linewidth}@{}}{\scriptsize $^{\dagger}$Also the FDR bound. $^{\ddagger}$The implicit claim that the winner beats the random start by a point, null when the start is already within a point of the winner.}
\end{tabular}
\end{table}

\begin{figure}[!ht]
\centering
\begin{subfigure}[t]{0.555\textwidth}
\centering
\includegraphics[width=\linewidth]{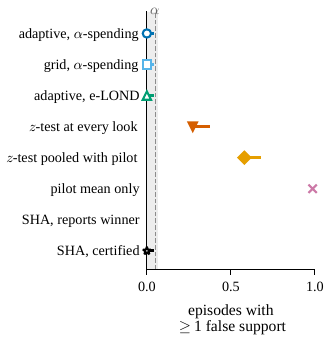}
\caption{Error control}
\label{fig:hpo-results-a}
\end{subfigure}\hfill
\begin{subfigure}[t]{0.415\textwidth}
\centering
\includegraphics[width=\linewidth]{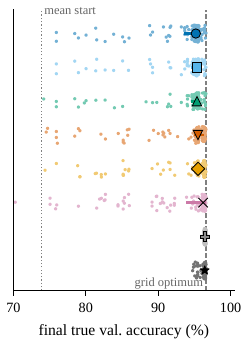}
\caption{Search performance}
\label{fig:hpo-results-b}
\end{subfigure}
\caption{\textbf{Certified arms hold the level; uncertified rules climb
higher.} (a)~Episodes with a false support (marker) and 99\% Wilson upper
bound (bar); grey band: predeclared $6.5\%$ ceiling; dashed: $\alpha$.
(b)~Final true accuracy per episode, interquartile range, and median;
dashed: grid optimum; dotted: mean random start.}
\label{fig:hpo-results}
\end{figure}

All \HPOIrisChecksTotal{} per-arm predicates passed, and all
\HPOIrisTracedTotal{} traced ledgers replayed and matched their in-process
episodes. The four certified arms made no false support in \HPOIrisSeeds{}
episodes each while supporting \HPOIrisAdaptiveFwerSupported{} to
\HPOIrisAdaptiveElondSupported{} claims (certified SHA
\HPOIrisShaCertifiedSupported{}); under alpha spending
\HPOIrisAdaptiveFwerNullAttempted{} null claims were attempted and none
supported, and no supported certified claim lies within two oracle standard
errors of $\delta$; with per-claim levels $0.05\cdot6/(\pi^2i^2)$ the
expected number of false supports under these near-nulls is far below one,
so the zero is not a sharp test of $\alpha$. The pilot-mean rule made a false
promotion in \HPOIrisPilotOnlyFWER\% of episodes, \HPOIrisPilotOnlyFalse{}
in all, and \HPOIrisPilotOnlyHarmful\% of its \HPOIrisPilotOnlySupported{}
promotions lowered true accuracy; the
$z$-test at every look failed in \HPOIrisNaivePeekFWER\%, mostly through
multiplicity over about five null claims per episode, and reusing the pilot
draws that selected the claim doubled this to \HPOIrisNaivePooledFWER\%.
SHA's reported winner exceeded its true accuracy by \HPOIrisShaOptimism{}
points (99\% lower bound \HPOIrisShaOptimismLower{}), because the maximum of
many noisy scores is biased upward \citep{jensen2000multiple}; certified SHA reports no score and ended
\HPOIrisShaVsCertifiedMean{} points below it.

\begin{figure}[!ht]
\centering
\begin{subfigure}[t]{0.47\textwidth}
\centering
\includegraphics[width=\linewidth]{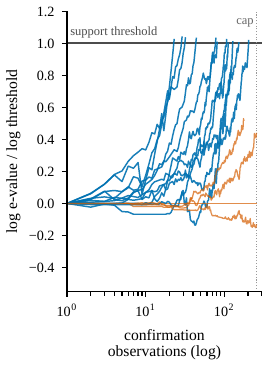}
\caption{E-value paths of one episode}
\label{fig:hpo-dynamics-a}
\end{subfigure}\hfill
\begin{subfigure}[t]{0.50\textwidth}
\centering
\includegraphics[width=\linewidth]{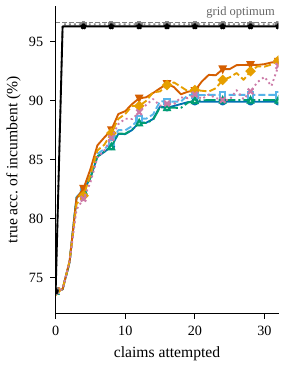}
\caption{Incumbent accuracy over claims}
\label{fig:hpo-dynamics-b}
\end{subfigure}\\[1pt]
\includegraphics[width=\textwidth]{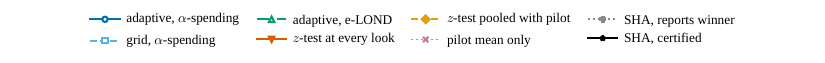}
\caption{\textbf{Certified arms move only on proof, so they climb more slowly
and stall earlier.} (a)~Log e-value over its support threshold for the 15 claims of
one traced episode; blue paths reach~1 and are supported, orange ran to the
cap. (b)~True accuracy of the incumbent after $k$ claims, mean over
\HPOIrisSeeds{} episodes per arm.}
\label{fig:hpo-dynamics}
\end{figure}

Certification cost the local explorer \HPOIrisPeekVsCertifiedMean{} points
against the $z$-test variant (paired 99\% interval
\HPOIrisPeekVsCertifiedCILow{} to \HPOIrisPeekVsCertifiedCIHigh{};
Figure~\ref{fig:hpo-dynamics}). The $z$-test arm promotes nearly twice as
often (\HPOIrisNaivePeekDiscoveries{} against
\HPOIrisAdaptiveFwerDiscoveries{} claims per episode), at a median of
\HPOIrisNaivePeekMedianN{} observations, and accepts one-to-two-point gains
with power \HPOIrisNaivePeekPowerWeak{}, whereas the
certified arm needs a median of \HPOIrisAdaptiveFwerMedianNWeak{}
observations for such a gain (power \HPOIrisAdaptiveFwerPowerWeak{}) and
stalls at one-step optima. The grid e-process supported claims with
\HPOIrisGridFwerMedianN{} median observations against
\HPOIrisAdaptiveFwerMedianN{} for the adaptive one, and e-LOND supported
\HPOIrisAdaptiveElondDiscoveries{} claims per episode against
\HPOIrisAdaptiveFwerDiscoveries{}.

\paragraph{Scope.}
\label{app:hpo-scope}
Starting points are uniform over the grid, so half of the supported claims have
gaps of five points or more, and only the last few claims of an episode
discriminate between arms. Every configuration is one small network on one
small table, and the local explorer is deliberately simple.

\section{Provider integration audits}
\label{app:integrations}

The synthetic audit exercises the live e-process and the online-allocation
code, but it bypasses the MCP interface, the compiler, and the provider
boundary. The integration audits therefore address three properties of the
successful path: whether the schema-v5 service fixes a claim before the
provider releases outcomes, whether it retains every released result, and
whether it reconstructs the same state from its event log. They do not test
malformed MCP requests, rejection by the compiler, process isolation, the
quality of claims, or the conditional-null declaration of the provider.
The README of the repository gives the commands that check each audit against
the frozen records.

\subsection{UCI Concrete evidence-retention trace}
\label{app:uci-trace}

The UCI trace in Figure~\ref{fig:pipeline} isolates evidence retention across
replication. It is a worked execution trace rather than a model comparison. An
LLM screened twelve predictors on 721 discovery rows and then registered one
claim: \texttt{engineered-v1} improves clipped absolute error over a
training-mean baseline by more than 3 MPa. Before collection began,
\emph{Prepare} compiled that claim with its bounded paired-error endpoint and
reserved the first held-out resource, and \emph{Activate} fixed the e-LOND level
$\alpha_1=0.06079$. The support
threshold was therefore $\log(1/\alpha_1)=2.80029$ throughout the trace.

The first held-out resource reached its cap after 78 observations with
$\log E=1.66971$, so the verification closed as inconclusive. Replication kept
the same claim index and level and began from that value. The second resource
then supplied 44 observations and contributed $\log E=1.14413$, which gives the
cumulative value $2.81384>2.80029$. The claim was therefore supported by the
two resources together, although neither resource crossed the threshold by
itself. Strict replay reconstructed all 127 events and 122 released
observations. The submission rule of the investigator required a readiness
score of at least $0.80$; the proposed 5 MPa follow-up scored $0.003$, so the
remaining two resources stayed sealed.

The investigator was Codex CLI 0.148.0 using the \texttt{gpt-5.6-sol} alias at
low reasoning effort. The exact claim and trajectory depend on this choice;
only the recorded checks of release order and replay are independent of the
model. The provider interface ran on the same machine as the investigator. The
trace therefore establishes the recorded release order and the replay result,
but not process isolation at the operating-system level, the absence of
leakage through unrecorded channels, or the statistical assumption of the
provider.

\subsection{CausalGame release and replay audit}
\label{app:causalgame}

The CausalGame audit applies the same release and replay checks in a live LLM
campaign. We preregistered 18 scenario--trial pairs and assigned each pair to
both agent conditions, for 36 completed sessions. The campaign therefore tests
the harness across repeated agent interactions; it neither covers the full
benchmark nor estimates a difference between the two conditions. In each
session, an LLM explored an intervention on a drone fleet before it submitted
its final design and survival claim. Only then could the host-side provider
invoke the pinned Stage-2 simulator, run the held-out survival evaluation on
1,000 drones, and send the outcomes to EvidenceTree.

The frozen evidence bundle allows a verifier to recompute the audit from the
public MCP calls, the frozen submissions, the provider receipts, and the final
EvidenceTree histories. All \CGAuditClaims{} claims were fixed before release,
their receipts matched the outcome prefixes in the ledger, and strict per-claim
replay passed. Together, the two family ledgers contain \CGAuditSupports{}
supported and \CGAuditInconclusives{} inconclusive claims. A supported claim
stops receiving outcomes when it crosses its threshold, so EvidenceTree
received \CGAuditObservations{} of the \CGAuditProviderOutcomes{} provider
outcomes (56.2\%); the receipts retain each complete native simulation. Each
agent condition used a separate online-testing family. After all sessions
completed, both family records were marked finished, and their final histories
replayed exactly.

\begin{table}[!ht]
\centering
\small
\caption{\textbf{Every CausalGame claim was prospectively gated and replayed.}
Counts describe the complete preregistered 18-pair campaign. Support and
inconclusive are ledger states, not truth labels.}
\label{tab:causalgame-integrity}
\setlength{\tabcolsep}{5pt}
\begin{tabular}{@{}lr@{}}
\toprule
Audit check & Observed \\
\midrule
Claim fixed before provider release & \CGAuditClaims{}/\CGAuditClaims{} \\
Receipt outcome prefix matches ledger & \CGAuditClaims{}/\CGAuditClaims{} \\
Strict per-claim replay & \CGAuditClaims{}/\CGAuditClaims{} \\
Final online-family replay & \CGAuditFamilies{}/\CGAuditFamilies{} \\
Supported / inconclusive states & \CGAuditSupports{} / \CGAuditInconclusives{} \\
Provider outcomes released & \CGAuditObservations{} / \CGAuditProviderOutcomes{} \\
Recorded events replayed & \CGAuditEvents{} \\
\bottomrule
\end{tabular}
\end{table}

The bundle verifier recomputes these predicates and counts before the renderer
writes the LaTeX macros. The sessions used the \texttt{gpt-5.6-terra} alias at
high reasoning effort with unseeded model sampling, so a new campaign would be
a replication rather than a bitwise rerun. The bundle omits the model
transcripts but retains the public tool traces and the evidence needed to
recheck prospective ordering, the equality of receipts and ledgers, and replay.
Its internal audit treats provider receipts as authoritative. Separately, a
re-execution against the pinned simulator reproduced all 36 frozen submissions,
all 1,000-outcome sequences, and all native metrics; the repository retains the
checked report. This re-execution verifies the contents of the receipts, not
the conditional-null assumption of the provider or the absence of leakage
through unrecorded channels. The campaign is not an experiment with a known
null ground truth, so it does not estimate task performance, an effect of the
investigator condition, the calibration of e-values, or a false-support rate.

\subsection{LLMServingSim comparison with and without EvidenceTree}
\label{app:llmservingsim}
\label{app:llmservingsim-interleaved}

\paragraph{Problem domain.}
LLMServingSim v1.1.0 \citep{cho2024llmservingsim,cho2025llmservingsim2} models
an inference server that processes streams of language-model requests. Each request first processes its prompt and then
generates output tokens. When several prompts share an initial token sequence,
prefix caching can reuse the corresponding computation; when they do not, the
same policy has no reuse to exploit. Batching changes how concurrent requests
share service. The effects of either intervention on latency and energy can
therefore depend on the composition of the workload and on load, not only on
the policy.

Each experimental workload contains 64 requests and crosses three observable
binary factors: prefix reuse (none or high), arrivals (sparse or bursty), and
request mix (prefill-heavy or decode-heavy). Four fixed policies cross prefix
caching (off or on) with batching (conservative or aggressive). The scientific
task is to recover conditional structure in this response surface: which
workload factor changes the latency and energy benefit of caching or batching,
and whether a policy that depends on the context improves on the conservative
baseline without caching. LLMServingSim supplies one reproducible domain for
this demonstration.

\paragraph{Instrument.}
The investigator explores by calling the MCP tool \texttt{run\_experiment}.
Each call selects the three factor levels, a public realization from 0 to 3,
and a pair of policies with caching off and on. It runs both policies on the
same request stream and writes the native files of the simulator: the workload,
the request records of each policy, and the energy record. The investigator
analyzes these files with its own code. Both conditions register typed claims
through the same tools, but only the EvidenceTree condition can advance a claim
against protected draws; it then sees only the observation count, the
cumulative $\log E$, the threshold, and the status. The investigator cannot
inspect the simulator source, the provider state, the hidden schedules, or the
confirmatory artifacts. This arrangement limits the tools that the
investigator can call; it does not establish process isolation at the
operating-system level.

\paragraph{Typed serving claims.}
Both claim templates are built from a fixed paired ``robust win.'' On one fresh
workload, a candidate policy earns endpoint 1 only if both policies complete
every request, the candidate reduces energy per completed request by at least
5\%, and its p95 latency is no more than 5\% above that of the baseline;
otherwise the endpoint is 0. The provider computes these endpoints and keeps
them sealed: EvidenceTree consumes them internally and releases only the
cumulative $\log E$, the status, and the observation count. A
factor-interaction claim states that the robust-win advantage of the candidate
over a baseline is larger at one level of prefix reuse, arrival pattern, or
request mix than at the other. Its observation subtracts the indicator of the
reference stratum from the indicator of the favored stratum and therefore lies
in $\{-1,0,1\}$. A conditional-policy-rule claim assigns one of the four
policies to each of the eight factor contexts and tests its robust-win
probability against the conservative baseline without caching. Registration
fixes the claim, its endpoint, a cap of protected observations (eight for a
factor interaction, sixteen for a policy rule), and a disjoint provider resource before any protected outcome is collected.

\paragraph{Protocol.}
The comparison uses four matched pairs of episodes, each pairing an
investigator with EvidenceTree and a control investigator without it. Every
episode used GPT-5.6 Terra at medium reasoning effort, with model settings
matched within each pair, and required executable analysis of the native
artifacts. Each investigator received exactly two authenticated calls in one
resumed thread and a budget of exactly eight public experiments and sixteen
policy evaluations. Both conditions had to spend the whole budget in the first
turn, and neither could request a public experiment in the second.

In the EvidenceTree condition, the first turn had to close a claim A, use its
protected state to choose at least one later experiment, and leave a distinct
claim B active. The server held the eighth public experiment in reserve until
claim A was terminal. The second turn could only complete claim B, update the
analysis of the raw artifacts, and freeze the final selection. In the control
condition, the first turn froze two distinct candidate claims without any
protected feedback, and the second turn performed the final analysis and
selection. Before the second call began, a strict checkpoint authenticated the
first transcript, the thread identifier, the simulator counters, the claims,
the provenance of the analysis, and the campaign label.

Before any episode of the reported launch existed, a precommit fixed the
prompts, the budgets, and the digests of the campaign, launcher, provider, and
claim source files. No episode could be replaced, and the evaluator could start
only after all eight episodes passed a dedicated audit. All eight episodes
completed the two-turn lifecycle and passed the audit.

The harness and the prompts were developed over earlier launches, which
included a one-turn variant of the protocol. None of those launches passed the
audit on all eight episodes, so none was evaluated, and no observation from
them enters the comparison. The reported campaign is the first launch that
passed.

\paragraph{Fresh evaluator.}
The host committed the evaluator design before any episode output was
published or inspected. After all eight episodes finished, the evaluator
scored every selected claim of both conditions on one shared bank of 128 fresh
simulated workloads, sixteen per factor context, disjoint from the public
realizations and from every confirmation resource. It scores a
factor-interaction claim by its mean robust-win contrast on this bank, over 64
balanced contrasts between favored and reference contexts, and a
conditional-policy-rule claim by its robust-win probability over all 128
workloads. For a factor interaction, the criterion is
met when the observed mean contrast is positive; it has no indifference band
and no requirement on a confidence interval. We therefore report the
continuous contrast and do not call the category statistical support or truth.
Policy-rule categories use the prespecified regions $\widehat q\geq0.70$,
$0.50<\widehat q<0.70$, and $\widehat q\leq0.50$. Results remain separated by
claim type, and values enter the manuscript only after four checks pass: the
episode artifacts, the audits for each condition, the EvidenceTree replay, and
the fresh evaluation.

\paragraph{Result.}
No EvidenceTree confirmation reached support, so the gate made
\LSSInterleavedETPublishable{} of the four selected claims publishable
(Table~\ref{tab:llmservingsim-interleaved}). The fresh evaluator later found
that \LSSInterleavedETSelectedMeeting{} of these four claims met their
prespecified criterion and that the other two fell on the null side. The
control would have published all four of its selections, and
\LSSInterleavedControlPublishableMeeting{} of them met the criterion.

\LSSInterleavedResultTable

Only the EvidenceTree condition consumed protected simulations and executed
the extra lifecycle actions; the control received neither that feedback nor
matching compute. The shared bank measures whether a selected claim meets a
prespecified criterion in this simulator. It is not ground truth, a hardware
deployment, or an independent evaluator draw for each episode. These
restrictions, the sample of four pairs, and the unequal compute limit the
comparison to descriptive evidence: it is not an equal-compute, randomized, or
powered estimate of the causal effect of EvidenceTree.

\section{Societal impact}
\label{app:societal}

Retaining released evidence and allocating error can reduce false support from
automated search. However, a support label can lend unwarranted credibility
when provider assumptions, outcome secrecy, or interpretation fail.
EvidenceTree records but cannot establish those conditions; support therefore
addresses only the registered statistical claim, not safety, fairness, causal
validity, or social value.

\end{document}